\documentclass[twocolumn,superscriptaddress,showpacs,aps,pre]{revtex4-2}

\usepackage[english]{babel}
\usepackage[dvips]{graphics}
\usepackage{graphicx,epsfig}
\usepackage{amsmath}
\usepackage{amsfonts}
\usepackage{amssymb}
\usepackage{xcolor}
\usepackage{multirow}
\usepackage[normalem]{ulem}
\usepackage{booktabs}
\usepackage{subcaption}
\usepackage{float}
\usepackage{makecell}
\usepackage{array}
\usepackage{lineno}
\usepackage{url}
\usepackage{breakurl}
\usepackage[breaklinks]{hyperref}
\usepackage{placeins}
\usepackage{amsthm}
\usepackage{tabularx}
\usepackage{bm}
\newcommand{\avgSOD}{\langle\textnormal{SOD}\rangle}
\newcommand{\avgTL}{\langle\textnormal{TL}\rangle}

\begin{document}

\title{%
A Structural Depth Ordering of Human and
AI Lexicons via Ontological Differentiation: \\
A New Semantics-Based Analytical
Framework
}

\author{P. Garc\'ia-Cuadrillero}
\email{pablo.garcia.cuadrillero@upm.es}
\affiliation{Complex Systems Group, Department of Applied Mathematics,
   Universidad Polit\'ecnica de Madrid,
   Avenida Juan de Herrera 6, 28040 Madrid, Spain.}

\author{F. Revuelta}
\email{fabio.revuelta@upm.es}
\affiliation{Complex Systems Group, Escuela Técnica Superior de Ingeniería Agronómica, Alimentaria y de Biosistemas, Universidad Politécnica de Madrid, Avenida Puerta de Hierro 2, 28040 Madrid, España.}

\author{J. A. Capit\'an}
\email{ja.capitan@upm.es (corresponding author)}
\affiliation{Complex Systems Group, Department of Applied Mathematics,
   Universidad Polit\'ecnica de Madrid,
   Avenida Juan de Herrera 6, 28040 Madrid, Spain.}

\begin{abstract}
The structural analysis of linguistic corpora has traditionally relied on graph-theoretic and statistical properties---degree distributions, centrality measures, clustering coefficients---which capture the topological organization of a lexicon but not the semantic depth encoded in the compositional nature of definitions. In this work, we introduce a complementary analytical tool grounded in the formalization of semantic distance. We posit that a human lexicon constitutes a Linguistic Model with a distinct, measurable semantic signature---one invisible to standard properties but revealed by recursive definitional analysis. We use a refined formulation of Strong Ontological Differentiation (SOD) together with the Termination Level (TL), both introduced in Ref.~\cite{GarciaCuadrillero2026PRE}, to uncover this signature. We conduct a large-scale comparative analysis across six corpora: four human-curated lexicons, a degree-preserving null model, and a lexicon generated by GPT-5.4. Our results are developed in three stages. First, we show that SOD and TL are largely independent of standard network properties while being strongly correlated with each other ($r=0.81$). Second, we confirm that standard properties trivially distinguish the null model but show the AI-generated corpus to be human-like on 8 of 10 independent measures. Finally, we apply SOD and TL to reveal a structural depth ordering across corpora: BIC-based model selection identifies the binomial distribution as the best fit of the TL distribution for all corpora, with its two parameters encoding a structural dichotomy---the success probability $p$ separates null ($p=0.66$) from intentional corpora ($p \approx 0.30$, AI included), while the depth parameter $n$ orders corpora as Null ($n{=}9$) $<$ Human ($n{=}22$--$23$) $<$ AI ($n{=}29$). On every TL-based distance metric, the AI corpus is maximally distant from the null model, placing it at the opposite extreme of a structural depth continuum: Null $<$ Human $<$ AI. SOD and TL can thus separate the null model from intentional language, detect structural differences between the AI and human corpora, and position any corpus along a continuum of semantic depth.
\end{abstract}

\maketitle


\section{Introduction}
\label{sec:intro}

The structural analysis of linguistic corpora is a central task in computational linguistics, with applications from lexicographic research to the assessment of machine-generated text. A rich toolkit of graph-theoretic and statistical methods exists for this purpose, capable of revealing the topological organization of lexical networks---their connectivity, hub structure, and path lengths. However, these tools do not directly probe the semantic depth encoded in the compositional nature of definitions. This limitation has become especially pressing with the rapid advancement of large language models (LLMs), from GPT-4 \cite{OpenAI2023GPT4} through GPT-4o \cite{OpenAI2024GPT4o} and GPT-5.4 \cite{OpenAI2025GPT54}, whose remarkable generative capabilities \cite{Bubeck2023SparksOfAGI} demand analytical methods that move beyond topological characterization \cite{Liang2022Helm, Chang2024Survey, Wei2022ChainOfThought, Bang2023Multitask}. Whether these models have developed a genuine understanding of linguistic structure or are acting as sophisticated ``stochastic parrots,'' reassembling statistical patterns without deeper comprehension \cite{Bender2021StochasticParrots, Mahowald2024Dissociating}, is a question that existing tools are not equipped to answer---precisely because they lack a formalization of semantic distance.

One powerful approach for analyzing such structure is to represent language as a complex network, where words are nodes and semantic or definitional relationships are edges \cite{Steyvers2005, Boccaletti2006}. Seminal work has shown that these lexical networks exhibit non-trivial topological properties like small-worldness and scale-free degree distributions, reflecting the underlying organization of human language \cite{Ferrer2001, Motter2002, Sigman2002}. This network perspective offers a way to move beyond sentential output and analyze the global architecture of a lexicon. While vector embedding techniques such as Word2Vec \cite{Mikolov2013Word2Vec} and GloVe \cite{Pennington2014} capture contextual proximity within these networks, and dedicated benchmarks such as SimLex-999 \cite{Hill2015SimLex} evaluate semantic similarity judgments, these are emergent statistical properties, not direct measures of the explicit, declarative structure encoded in dictionary definitions \cite{Devlin2018BERT, Rogers2020Primer, Camacho2018WordEmbeddings}.

In our preceding work \cite{GarciaCuadrillero2026PRE}, we introduced Ontological Differentiation (OD) as a first-principles framework and established Strong Ontological Differentiation (SOD) as its primary measure for quantifying semantic distance. By recursively expanding the definitions of two concepts and measuring the depth at which their constituent parts overlap, SOD provides a measure of semantic divergence that is grounded in the lexicon's own axiomatic framework. This approach is distinct from statistical co-occurrence or network path length, offering a unique lens through which to view linguistic architecture \cite{GarciaCuadrillero2026PRE}.

Recent work has shown that LLMs can generate linguistic networks that closely match human ones on standard structural properties such as degree distributions, clustering coefficients, and community structure \cite{Fang2025LLMNetworks}, while stylometric analyses of lexical and syntactic features can detect subtle statistical fingerprints of machine-generated text \cite{Petukhova2025Stylometry}. However, a critical finding is that structural topology alone is often insufficient to distinguish LLM-generated networks from human-authored ones; detection requires deeper, content-based signals \cite{Ferrara2025StructurallyHuman}. This motivates the search for structural measures that go beyond standard network properties to probe the intrinsic semantic architecture of a lexicon.

In this paper, we present the OD framework as a semantics-based analytical tool that addresses this gap. We posit that a human-curated lexicon constitutes a ``Linguistic Model'' with a distinct, measurable structural signature. SOD and its associated Termination Level (TL) formalize semantic distance through recursive definitional analysis, providing measures that complement standard network properties. We test the analytical capacity of these measures through a large-scale comparative analysis of six distinct corpora spanning a spectrum of structural complexity: three lexicons derived from the Simple English Wiktionary (a baseline and two derivatives representing data sparsity and aggressive curation); a fourth human lexicon from Merriam-Webster incorporating polysemy (serving as an external validation against the real-world complexity of multiple word senses); a randomized null model; and a lexicon generated by OpenAI's GPT-5.4 model \cite{OpenAI2025GPT54}.

The investigation unfolds in three distinct stages, mirroring our Results section. First, we demonstrate that SOD and TL are largely independent of both lexical properties---such as \textit{definition length} and \textit{token frequency}---and network properties---such as \textit{in-degree} \cite{Jeong2001}, \textit{PageRank} \cite{Brin1998PageRank}, and \textit{betweenness centrality} \cite{Freeman1977Centrality}---while being strongly correlated with each other. This confirms that SOD and TL capture an aspect of linguistic structure distinct from both textual and topological characterizations.

Second, we examine the capacity of standard lexical and network properties to distinguish between our corpora. While these properties trivially separate the null model from intentional language, the AI-generated corpus exhibits property distributions closer to those of human corpora on the majority of independent measures---with the few exceptions being attributable to tunable prompt parameters rather than structural deficiencies.

Finally, we apply SOD and TL to reveal what these standard properties do not show: a structural depth ordering---Null $<$ Human $<$ AI---encoded in the parameters of the binomial distribution that best fits all corpora's TL distributions (according to the Bayesian Information Criterion, BIC). The success probability $p$ separates the null model from intentional language, while the depth parameter $n$ orders corpora from shallow (Null, $n{=}9$) through moderate (Human, $n{=}22$--23) to deep (AI, $n{=}29$), with the AI corpus maximally distant from the null model on every TL-based metric. SOD and TL can thus separate, detect, and position corpora along a continuum of semantic depth, demonstrating their value as a semantics-based analytical tool for the structural characterization of linguistic corpora.

\section{Methodology}
\label{sec:methods}

The core of our investigation is a large-scale comparative analysis of the structural properties of six distinct lexicons, centered on the Ontological Differentiation framework. This section presents the OD methodology and its key measures (SOD and TL), details the design and generation of each corpus, and describes the statistical methods used for the comparative analysis.

\subsection{Ontological Differentiation Framework}

The primary tool for this work is Ontological Differentiation (OD), a first-principles method for measuring the semantic distance between concepts based on the recursive overlap of their definitions. We focus specifically on Strong Ontological Differentiation (SOD) as the primary measure and its associated Termination Level (TL) as a depth indicator. For a complete theoretical and mathematical formulation of the OD framework, we refer the reader to Ref.~\cite{GarciaCuadrillero2026PRE}. A worked example of the SOD calculation and schematic visualizations of the process are presented below in Section~\ref{subsec:worked_example}.

\subsubsection{SOD Scoring: Updated Formulation}

For any pair of words $(i,j)$ in a lexicon, the SOD computation proceeds by recursively expanding their definitions. At each expansion level $\ell$, all elements from the previous level are expanded by looking up their definitions in the lexicon, and the resulting elements are tracked cumulatively for each side. An element is cancelled when it has appeared in both sides' cumulative expansion histories, indicating a point of definitional overlap. Crucially, cancellation is a labeling operation, not an exclusion: cancelled elements continue to be expanded at subsequent levels alongside uncancelled ones. The process terminates when, at some level, all elements on at least one side have been cancelled---meaning that side's entire definitional content has been accounted for by the opposite side. The Termination Level (TL) for a pair is defined as the depth $\ell$ at which this convergence occurs.

\begin{figure}[h!]
    \centering
    \includegraphics[width=\columnwidth]{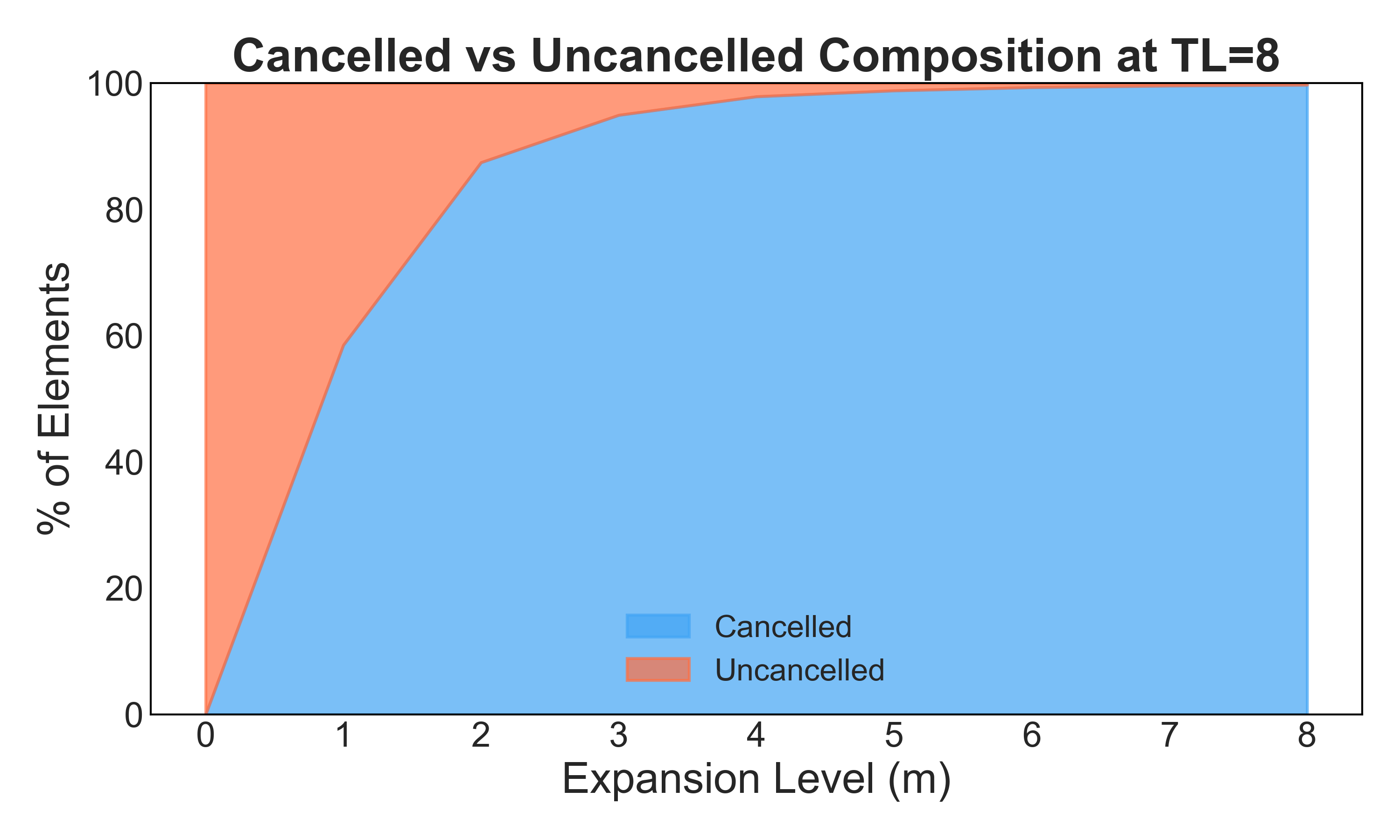}
    \caption{Composition of cancelled vs.\ uncancelled elements at each expansion level for pairs with Termination Level$\,=8$ in the Ground Filtered corpus. Cancelled elements (blue) dominate increasingly at deeper levels, confirming that shared definitional content grows rapidly with recursive expansion.}
    \label{fig:cancellation_growth}
\end{figure}

In Ref.~\cite{GarciaCuadrillero2026PRE}, the SOD score was defined as the weighted sum of cancelled (shared) elements accumulated across all levels. In this work, we adopt a refined formulation: the SOD score is instead the weighted sum of uncancelled (unique) elements at the point of convergence. This change provides a more direct measure of semantic distance. Cancelled elements represent shared definitional content between two concepts, and their count grows rapidly with each recursive level as more common ground is inevitably uncovered (see Fig.~\ref{fig:cancellation_growth}). Uncancelled elements, by contrast, represent what genuinely separates the two concepts---the definitional content that resists overlap. By scoring uncancelled rather than cancelled elements, SOD directly quantifies the residual dissimilarity between two concepts. A higher SOD score thus indicates greater semantic dissimilarity, while a higher TL indicates that deeper recursive expansion was required before convergence. These two indicators capture complementary aspects of semantic structure: SOD measures the magnitude of divergence, while TL indicates the depth at which convergence is achieved.

We note that the cancellation and termination rules used here represent one natural choice among several possible formulations. Alternative rule sets can be defined within the OD framework, and we are actively exploring their properties. The uncancelled-element scoring adopted in this work was selected because it provides the most intuitive interpretation of semantic distance: it directly quantifies the residual content that separates two concepts.

\begin{figure*}[t]
    \centering
    \includegraphics[width=\textwidth]{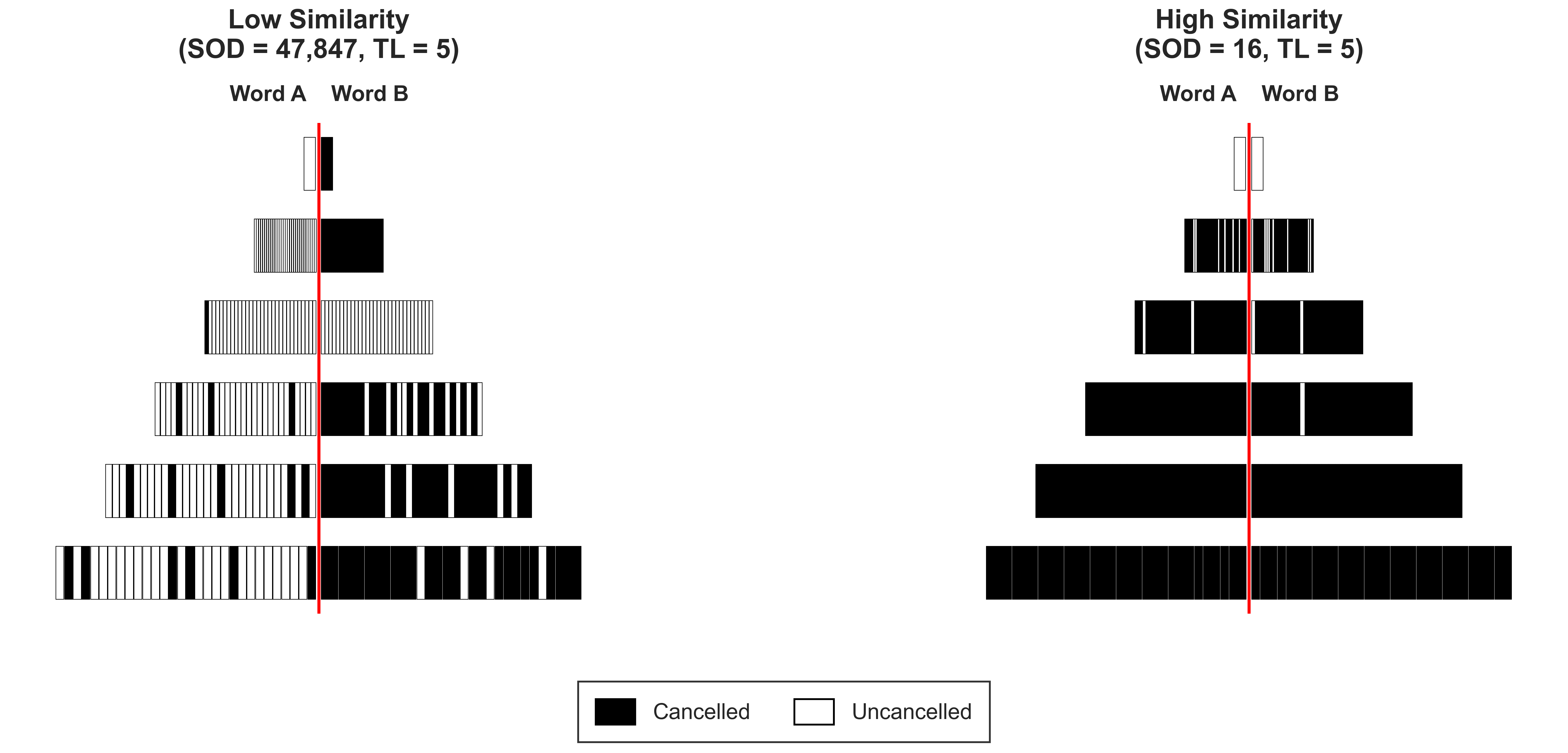}
    \caption{Schematic illustration of the Strong Ontological Differentiation scoring intuition using real word pairs from the Ground Filtered corpus. Each pyramid represents the recursive expansion of a word pair, split by a vertical line into two sides. Black cells denote cancelled elements (shared content); white cells denote uncancelled elements (unique content). Left: a pair with many uncancelled elements has high SOD (low similarity). Right: a pair with few uncancelled elements has low SOD (high similarity). Both pairs terminate at the same depth (same Termination Level).}
    \label{fig:pyramid_sod}
\end{figure*}

\begin{figure*}[t]
    \centering
    \includegraphics[width=\textwidth]{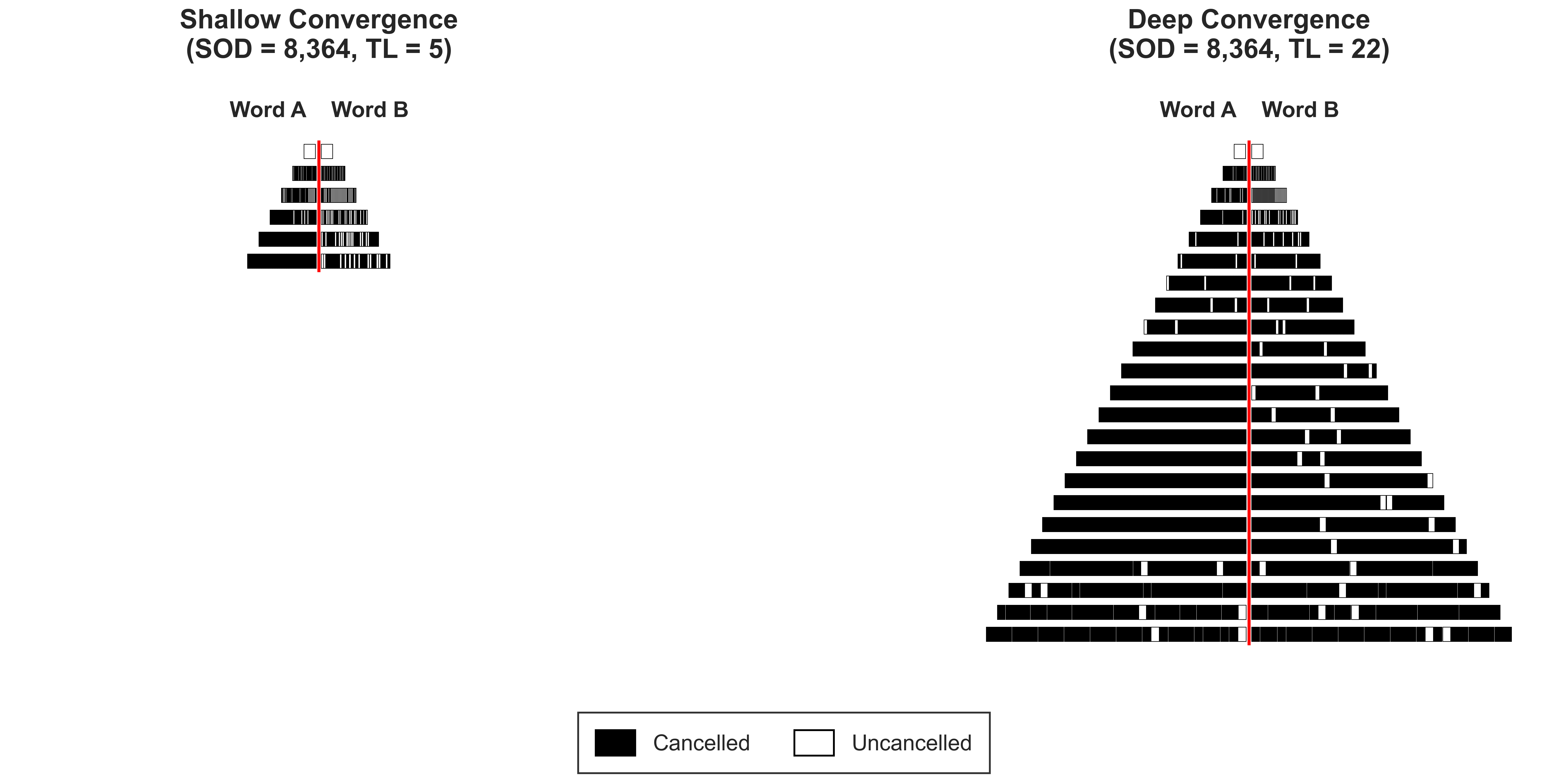}
    \caption{Schematic illustration of the Termination Level indicator using real word pairs from the Ground Filtered corpus. Both pairs have the same Strong Ontological Differentiation value, but the left pair converges after 5 levels while the right pair requires 22 levels. The Termination Level captures this additional dimension: deeper convergence indicates that more recursive expansion was needed before one side's content was fully accounted for. To preserve the proportional size comparison between the two pyramids, the left pyramid retains the same per-level dimensions as the right, resulting in a compact representation. In the right pyramid, uncancelled cells at deeper levels have been enlarged for visual clarity; in practice they would be far smaller relative to the total number of elements at those depths.}
    \label{fig:pyramid_tl}
\end{figure*}

The intuition is illustrated schematically in Figs.~\ref{fig:pyramid_sod} and~\ref{fig:pyramid_tl}. Figure~\ref{fig:pyramid_sod} contrasts two word pairs that terminate at the same depth: the pair with many uncancelled elements (white cells) has a high SOD, indicating low similarity, while the pair with few uncancelled elements has a low SOD. Figure~\ref{fig:pyramid_tl} shows two pairs with the same SOD score but different TL: the pair requiring deeper expansion has a higher TL, indicating that more recursive depth was needed before the definitional content of one side was fully accounted for by the other.

\begin{figure}[h!]
    \centering
    \includegraphics[width=\columnwidth]{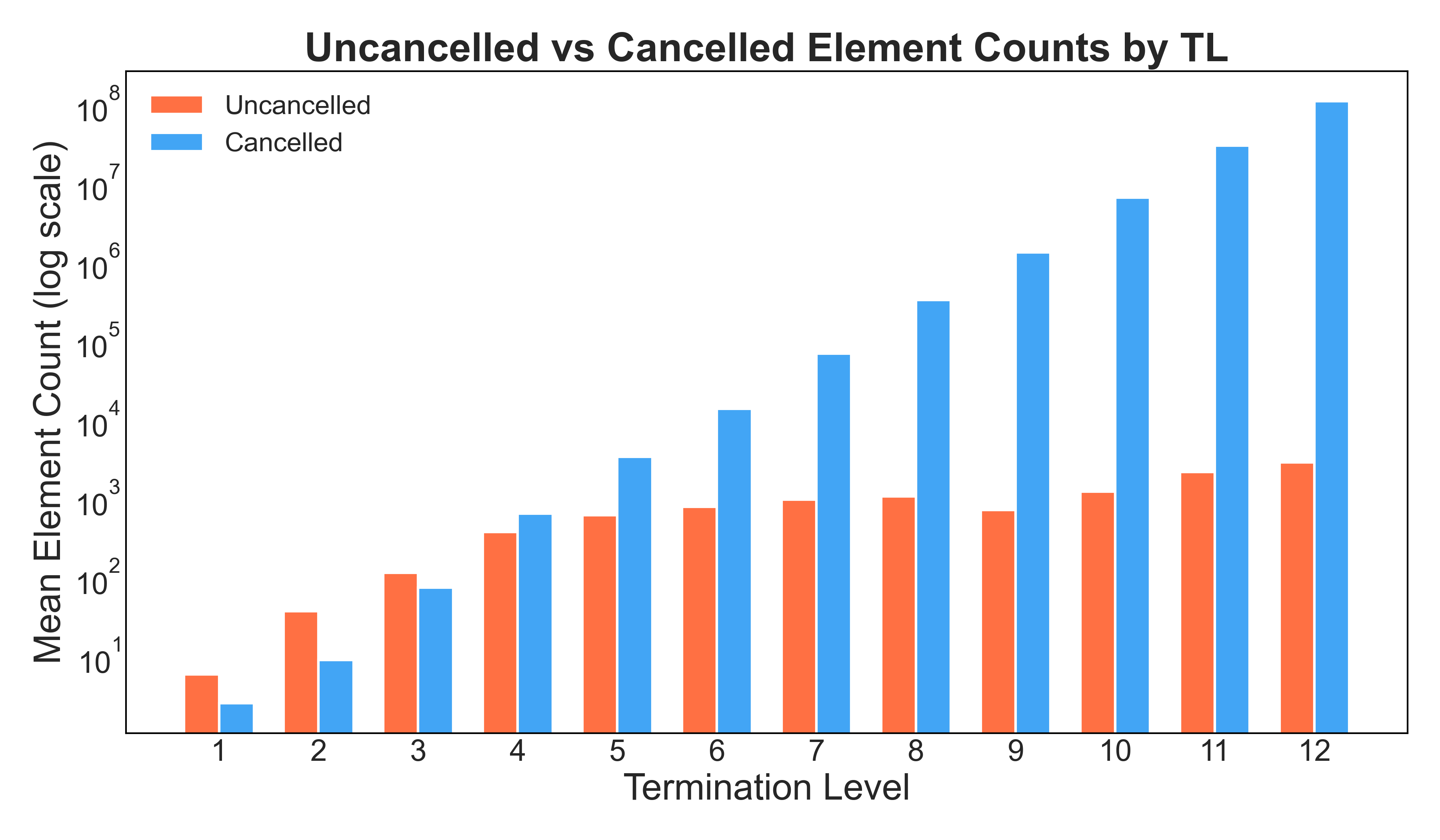}
    \caption{Mean uncancelled and cancelled element counts (log scale) as a function of Termination Level. Cancelled elements grow exponentially with depth, while uncancelled elements grow more slowly, demonstrating that scoring uncancelled elements captures the residual dissimilarity rather than the rapidly accumulating shared content.}
    \label{fig:u_vs_r_counts}
\end{figure}

\subsubsection{Worked Example}
\label{subsec:worked_example}

To illustrate the SOD process concretely, we trace through the calculation for the pair (job, business) using a toy lexicon (adapted from Ref.~\cite{GarciaCuadrillero2026PRE}, now with the uncancelled-element scoring). Table~\ref{tab:sod_example} shows the complete computation.

The definitions are expanded recursively. At each level, the cancellation rule is applied: any element appearing in both sides' cumulative expansion histories is marked as cancelled. In the table, cancelled elements are shown in \textbf{bold}. The process terminates at Level~2 because, at that point, all elements on the ``job'' side at Level~1---\{pay, money, service\}---have been cancelled. In general, the SOD process terminates whenever all elements on any one side at any level are fully cancelled; in this case, that condition is first met at Level~1 of the ``job'' side after the Level~2 expansion.

The SOD score counts uncancelled elements, weighted by level:
\begin{itemize}
    \item Level~0: job and business are uncancelled (2 elements), but $2 \times 0 = 0$.
    \item Level~1: buy and sell remain uncancelled ($2 \times 1 = 2$).
    \item Level~2: coin, note, obtain, and gain remain uncancelled ($4 \times 2 = 8$).
\end{itemize}
The final SOD score is $\text{SOD}(\text{job}, \text{business}) = 10$, with TL~$= 2$.

\begin{table*}[t]
  \centering
  \small
  \setlength\tabcolsep{4pt}
  \renewcommand{\arraystretch}{1.3}
  \begin{tabular}{
      |>{\raggedright\arraybackslash}m{0.24\textwidth}
      |>{\centering\arraybackslash}m{0.12\textwidth}
      |>{\raggedright\arraybackslash}m{0.17\textwidth}
      |>{\raggedright\arraybackslash}m{0.19\textwidth}
      |>{\centering\arraybackslash}m{0.12\textwidth}|
    }
    \hline
    \makecell[c]{\textbf{Definitions}}
      & \makecell[c]{\textbf{Level}}
      & \makecell[c]{\textbf{``job'' side}}
      & \makecell[c]{\textbf{``business'' side}}
      & \makecell[c]{\textbf{Uncancelled}\\\textbf{Score}} \\
    \hline

    \multirow[c]{3}{0.24\textwidth}{
      $\!$job: [pay, money, service]\\[6pt]
      business: [buy, sell, service]\\[6pt]
      pay: [give, money]\\[6pt]
      money: [coin, note]\\[6pt]
      service: [work, consume]\\[6pt]
      buy: [pay, money, obtain]\\[6pt]
      sell: [give, gain, money]
    }
    & \makecell[c]{Level 0}
    & \makecell[c]{job}
    & \makecell[c]{business}
    & \makecell[c]{\(2\times0=0\)} \\
    \cline{2-5}

    & \makecell[c]{Level 1}
    & \makecell[c]{\textbf{pay}\\\textbf{money}\\\textbf{service}}
    & \makecell[c]{buy\\sell\\\textbf{service}}
    & \makecell[c]{\(2\times1=2\)} \\
    \cline{2-5}

    & \makecell[c]{Level 2}
    & \makecell[c]{\textbf{give}\\\textbf{money}\\coin\\note\\\textbf{work}\\\textbf{consume}}
    & \makecell[c]{\textbf{pay}\\\textbf{money}\\obtain\\\textbf{give}\\gain\\\textbf{money}\\\textbf{work}\\\textbf{consume}}
    & \makecell[c]{\(4\times2=8\)} \\
    \hline

    \multicolumn{5}{|c|}{\textbf{SOD(job, business) = 10 \quad\quad TL = 2}} \\
    \hline
  \end{tabular}
    \caption{Worked example of the Strong Ontological Differentiation calculation for the pair (job, business). Definitions from a lexicon are expanded recursively. After each level, elements appearing in both sides' cumulative histories are cancelled (shown in \textbf{bold}). The process terminates at Level~2, when all elements on the ``job'' side at Level~1 become fully cancelled---the general termination condition being that all elements on any one side at any level are cancelled. The SOD score is the weighted sum of uncancelled (non-bold) elements: $0 + 2 + 8 = 10$.}
  \label{tab:sod_example}
\end{table*}

\subsubsection{Per-Word Summary Indicators}

The central indicators for this paper are the log-averaged SOD score and the average TL. For each word $i$ in a given lexicon of size $N$, we compute pairwise SOD and TL scores with every other word $j$. The arithmetic mean of SOD scores is:
\begin{equation} \label{eq:avg_sod}
\text{Avg\_SOD}_i = \frac{1}{N-1} \sum_{j \neq i} \text{SOD}(i, j).
\end{equation}
Because SOD scores span several orders of magnitude, our final per-word SOD measure is the base-10 logarithm:
\begin{equation} \label{eq:log_avg_sod}
\avgSOD = \log_{10}(\text{Avg\_SOD}_i + 1).
\end{equation}
For TL, no logarithmic transformation is needed since its values lie on a natural integer scale (ranging from 0 to 22 in the corpora studied here, though this range is not a fundamental limit and will vary with the lexicon). The per-word average TL is simply:
\begin{equation} \label{eq:avg_tl}
\avgTL = \frac{1}{N-1} \sum_{j \neq i} \text{TL}(i, j).
\end{equation}

In addition to these per-word summaries, the full distribution of pairwise TL values across all $\sim N^2/2$ word pairs constitutes a rich characterization of a lexicon's structural depth, which forms the basis of our distributional analysis in Section~\ref{subsec:distributional_signature}.

\subsection{Corpus Design and Generation}
\label{subsec:corpus_design}

To perform a robust comparative analysis, we deliberately designed a suite of six linguistic models spanning a spectrum of structural complexity. All six corpora share a common vocabulary basis: the headword list of the Ground Filtered corpus, which retains only nouns, adjectives, and verbs in their base (lemmatized) form. This constraint ensures that all definitions and headwords belong to the same part-of-speech classes across all corpora, enabling a controlled comparison. A universal prerequisite for our OD-based analysis is that each lexicon must be structurally self-contained, meaning every token used in a definition must also exist as a headword within that same lexicon. To satisfy this condition, an iterative pruning process was applied to all six corpora after their initial generation. The final, post-pruning vocabulary sizes and average definition lengths are detailed in Table~\ref{tab:corpus_summary}.

\begin{table}[h!]
    \centering
    \caption{Summary of corpus properties after pruning. $N$ denotes vocabulary size (number of words), Avg.~Def.~Len.\ is the mean number of tokens per definition, and Total Pairs is the number of unique word pairs analyzed ($\approx N(N-1)/2$).}
    \label{tab:corpus_summary}
    \begin{tabular}{l r r r}
        \toprule
        \textbf{Corpus} & $N$ & \textbf{Avg. Def. Len.} & \textbf{Total Pairs} \\
        \midrule
        Ground Filtered & 17{,}981 & 4.50 & 159{,}773{,}610 \\
        Random Removal & 17{,}974 & 4.30 & 160{,}146{,}960 \\
        Targeted Removal & 17{,}699 & 3.38 & 154{,}700{,}069 \\
        Null Model & 17{,}987 & 4.58 & 161{,}757{,}091 \\
        AI Generated & 15{,}490 & 3.54 & 115{,}765{,}838 \\
        Complex & 16{,}834 & 4.83 & 140{,}860{,}592 \\
        \bottomrule
    \end{tabular}
\end{table}

\begin{enumerate}
    \item \textbf{Controlled Human Models}: This group of three corpora serves as our generalized model for human language. Rather than introducing the uncontrolled variables (e.g., authorship, style, era) inherent in comparing disparate dictionaries, we follow a more rigorous approach by creating a single baseline and two derivatives from the Simple English Wiktionary (queried May 2026). This allows us to establish fundamental structural principles in a controlled environment and then test how those principles behave under systemic perturbations. A key methodological choice for these models was the use of only the first provided definition for each headword, creating an internally consistent representation of language.
    \begin{itemize}
        \item Ground Filtered (GF): The baseline for our generalized human model, created by applying standard part-of-speech filtering and lemmatization to the Simple English Wiktionary. After pruning, it contains $N=17{,}981$ words.
        \item Random Removal (RR): A derivative designed to simulate the effects of data sparsity or less comprehensive definitions. One token was randomly removed from each multi-token definition in the Ground Filtered set. It contains $N=17{,}974$ words.
        \item Targeted Removal (TR): A derivative simulating aggressive curation or a highly regularized authorial style. A predefined list of 20 common, high-frequency words was eliminated from all definitions. It contains $N=17{,}699$ words.
    \end{itemize}

    \item \textbf{Complex Human Model (Complex)}: To validate the principles derived from our controlled models, we introduced a corpus from a completely different, independent source: the Merriam-Webster Online Dictionary (queried May 2026). To ensure a controlled comparison of vocabulary, the headwords queried were identical to our Ground Filtered baseline. For each headword, if multiple homograph entries of the same part of speech were available, the first definitions from up to two such entries were fused into a single combined definition. This approach deliberately introduces complexity arising from polysemy---distinct meanings of the same word---while avoiding the confounding effect of mixing different parts of speech. After pruning, this corpus contains $N = 16{,}834$ words.

    \item \textbf{Null Model}: This corpus serves as our randomized control, representing a complete lack of semantic structure. It was generated using a degree-preserving configuration model based on the network of the Ground Filtered corpus and thus has an identical degree sequence but with scrambled connections. After pruning, it contains $N=17{,}987$ words.
    
    \item \textbf{AI-Generated Model}: This corpus was produced by the large language model GPT-5.4, using the common vocabulary shared across all corpora as its headword list. The prompt instructed the model to produce definitions consisting exclusively of nouns, adjectives, and verbs in their base form---matching the part-of-speech constraint of the human corpora. To ensure that the AI-generated definitions have a comparable definition-length distribution to the human corpora, we employed a distribution-controlled generation strategy: words were randomly shuffled and assigned to batches, each constrained to produce definitions of a specific target length according to a predefined distribution derived from the average of the Ground Filtered and Complex (Merriam-Webster) corpora. This target distribution ranges from 1 to 30 tokens, with the bulk of definitions (20\%) at 3 tokens and a gradually decreasing tail. Table~\ref{tab:def_length_dist} compares the resulting definition-length statistics across all corpora. After pruning, the AI-generated lexicon contains $N=15{,}490$ words.

\begin{table}[h!]
    \centering
    \caption{Definition length statistics across corpora, showing that the distribution-controlled AI generation produces a definition-length profile comparable to the human corpora. $\mu$: mean, $\sigma$: standard deviation, Md: median, CV: coefficient of variation.}
    \label{tab:def_length_dist}
    \begin{tabular}{l c c c c c}
        \toprule
        \textbf{Corpus} & $\mu$ & $\sigma$ & \textbf{Md} & \textbf{Mode} & \textbf{CV} \\
        \midrule
        Ground Filtered & 4.50 & 2.37 & 4 & 3 & 0.53 \\
        Random Removal & 4.30 & 2.39 & 4 & 3 & 0.56 \\
        Targeted Removal & 3.38 & 2.12 & 3 & 2 & 0.63 \\
        Complex & 4.83 & 3.58 & 4 & 3 & 0.74 \\
        AI Generated & 3.54 & 2.13 & 3 & 2 & 0.60 \\
        Null Model & 4.58 & 2.41 & 4 & 3 & 0.53 \\
        \bottomrule
    \end{tabular}
\end{table}
\end{enumerate}

\subsection{Data and Code Availability}
The full source code for the OD calculation engine, the analysis pipeline, the complete prompt used to generate the AI corpus, and the scripts to generate all figures and reports presented in this paper are openly available in our GitHub repository: \url{https://github.com/pablogc1/OD-in-Linguistic-Models}.

\subsection{Analysis Pipeline}

Our analysis pipeline proceeds in two stages. The first stage involves computing, for every word in each corpus, the full set of pairwise SOD and TL values along with a comprehensive suite of lexical and network properties. The second stage uses this data to perform comparative statistical analysis.

\paragraph{Stage 1: Property Calculation}
For each word, we calculate:
\begin{itemize}
    \item \textbf{Ontological Differentiation Indicators:} The log-averaged SOD score ($\avgSOD$) as defined in Eq.~\ref{eq:log_avg_sod}, and $\avgTL$ as defined in Eq.~\ref{eq:avg_tl}. In addition, the full distribution of pairwise TL values is retained for distributional analysis.

    \item \textbf{Lexical Properties:} These properties are derived directly from the text of a word's definition.
    \begin{itemize}
        \item \textit{Definition length}: The number of tokens in a word's definition.
        \item \textit{Avg.\ def.\ token frequency}: The average corpus-wide frequency of the tokens constituting a word's definition.
        \item \textit{Max.\ def.\ token frequency}: The maximum frequency observed among the tokens in a word's definition.
        \item \textit{Avg.\ def.\ token length}: The average definition length of the tokens forming a word's definition, serving as a proxy for constituent complexity.
    \end{itemize}

    \item \textbf{Network Properties:} These properties are derived from the lexicon's directed graph structure, where words are nodes and definition terms form directed edges.
    \begin{itemize}
        \item \textit{Out-degree}: The number of outgoing edges from a node (identical to \textit{definition length}).
        \item \textit{In-degree}: The number of incoming edges (identical to a word's frequency of use in other definitions).
        \item \textit{PageRank}: A measure of a node's influence \cite{Brin1998PageRank}.
        \item \textit{Clustering coefficient}: The degree to which a word's definitional neighbors are interconnected.
        \item \textit{Closeness centrality}: How close a word is, on average, to all other words in the network \cite{Freeman1977Centrality}.
        \item \textit{Betweenness centrality}: How often a word lies on the shortest paths between other pairs \cite{Freeman1977Centrality}.
        \item \textit{Avg.\ path length}: The average shortest-path distance from a word to all reachable nodes.
    \end{itemize}
\end{itemize}

\paragraph{Stage 2: Comparative Statistical Analysis}
Our comparative analysis employs three complementary approaches:
\begin{enumerate}
    \item \textbf{Correlation analysis}: We compute Pearson correlations between $\avgSOD$, $\avgTL$, and all lexical/network properties within each corpus to establish the independence of OD measures from standard properties.
    \item \textbf{Cross-corpus property comparison}: For each network property, we compute the Kolmogorov--Smirnov statistic between the distributions of the AI-generated and null model corpora relative to a human reference cluster (the average of the four human corpus distributions). This quantifies how closely each model approximates human-like distributions on standard properties.
    \item \textbf{Distributional fitting and divergence}: Since TL is a discrete, non-negative integer quantity, we fit discrete parametric distributions---Poisson, binomial, and negative binomial---to the full pairwise TL distributions of each corpus. Model selection is performed using the Bayesian Information Criterion (BIC), with goodness-of-fit assessed via the chi-square test. We compute Jensen--Shannon (JS) divergence between corpora to quantify structural similarity at the deepest level.
\end{enumerate}

\section{Results}
\label{sec:results}

\subsection{SOD and TL Are Independent from Standard Lexical and Network Properties}
\label{subsec:independence}

We begin by showing that the OD-derived indicators---$\avgSOD$ and $\avgTL$---are independent from standard network properties, confirming that they capture a different aspect of linguistic structure. This analysis is performed on the Ground Filtered corpus ($N=17{,}981$ words) and establishes the interpretive foundation for the subsequent stages.

\begin{figure}[h!]
    \centering
    \includegraphics[width=\columnwidth]{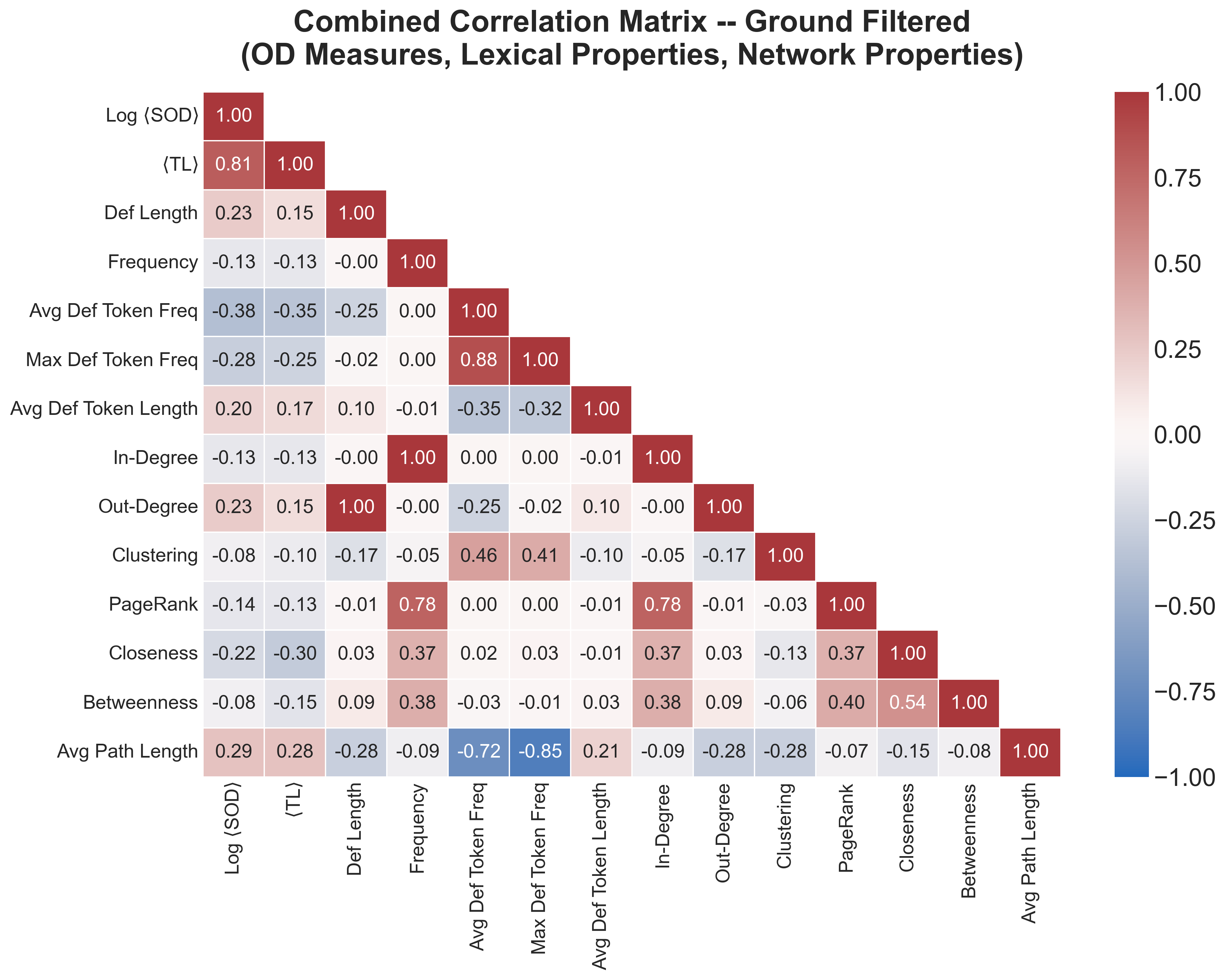}
    \caption{Combined Pearson correlation heatmap for the Ground Filtered corpus ($N=17{,}981$). The strong mutual correlation between $\avgSOD$ and $\avgTL$ ($r=0.810$) contrasts with their uniformly weak correlations with standard network properties, establishing Ontological Differentiation as an independent structural dimension.}
    \label{fig:combined_heatmap}
\end{figure}

The combined correlation heatmap (Fig.~\ref{fig:combined_heatmap}) reveals two key findings. First, $\avgSOD$ and $\avgTL$ are strongly correlated with each other ($r=0.810$), confirming that both capture complementary aspects of the same underlying semantic structure: SOD measures the magnitude of definitional divergence, while TL indicates the recursive depth required for convergence.

Second, both are at most weakly correlated with all standard lexical and network properties. As detailed in Table~\ref{tab:correlation_summary}, the strongest correlations are with properties related to the content of definitions (\textit{token frequency}, \textit{token length}), reaching at most $|r| \approx 0.38$, while correlations with canonical network centrality measures remain uniformly weak ($|r| < 0.22$ for $\avgSOD$, $|r| < 0.31$ for $\avgTL$).

These results are summarized quantitatively in Table~\ref{tab:correlation_summary}. The key finding is clear: while $\avgSOD$ and $\avgTL$ show moderate correlations with properties related to the content of definitions (\textit{token frequency}, \textit{token length}), they are largely decoupled from a word's topological role in the network. Since OD is grounded in recursive definitional depth rather than network connectivity, it provides an independent diagnostic tool that complements standard measures in the analyses that follow.

\begin{table}[h!]
    \centering
    \caption{Key Pearson correlation coefficients for the log-averaged Strong Ontological Differentiation score ($\avgSOD$) and the average Termination Level ($\avgTL$) with lexical and network properties in the Ground Filtered corpus ($N=17{,}981$).}
    \label{tab:correlation_summary}
    \begin{tabularx}{\columnwidth}{@{}>{\raggedright\arraybackslash}X r r@{}}
        \toprule
        \textbf{Property} & $\avgSOD$ & $\avgTL$ \\
        \midrule
        \multicolumn{3}{l}{Mutual correlation} \\
        \quad $\avgSOD$ / $\avgTL$ & \multicolumn{2}{c}{0.810} \\[1ex]
        \multicolumn{3}{l}{Lexical Properties} \\
        \quad \textit{Def.\ length} (\textit{out-degree}) & 0.235 & 0.151 \\
        \quad \textit{Frequency} (\textit{in-degree}) & $-0.128$ & $-0.132$ \\
        \quad \textit{Avg.\ def.\ token freq.} & $-0.376$ & $-0.351$ \\
        \quad \textit{Max.\ def.\ token freq.} & $-0.281$ & $-0.255$ \\
        \quad \textit{Avg.\ def.\ token length} & 0.199 & 0.169 \\[1ex]
        \multicolumn{3}{l}{Network Properties} \\
        \quad \textit{Clustering coeff.} & $-0.083$ & $-0.104$ \\
        \quad \textit{PageRank} & $-0.137$ & $-0.133$ \\
        \quad \textit{Closeness centrality} & $-0.217$ & $-0.305$ \\
        \quad \textit{Betweenness centrality} & $-0.078$ & $-0.149$ \\
        \quad \textit{Avg.\ path length} & 0.288 & 0.284 \\
        \bottomrule
    \end{tabularx}
\end{table}

\subsection{Standard Properties Distinguish Null from Intentional Language}
\label{subsec:standard_properties}

Having established that SOD and TL are independent from standard lexical and network properties, we now examine what those standard properties can reveal. We ask: do standard network properties distinguish between our corpora, and if so, where does the AI-generated corpus fall relative to human language and the null model?

\begin{figure*}[t!]
    \centering
    \includegraphics[width=0.95\textwidth]{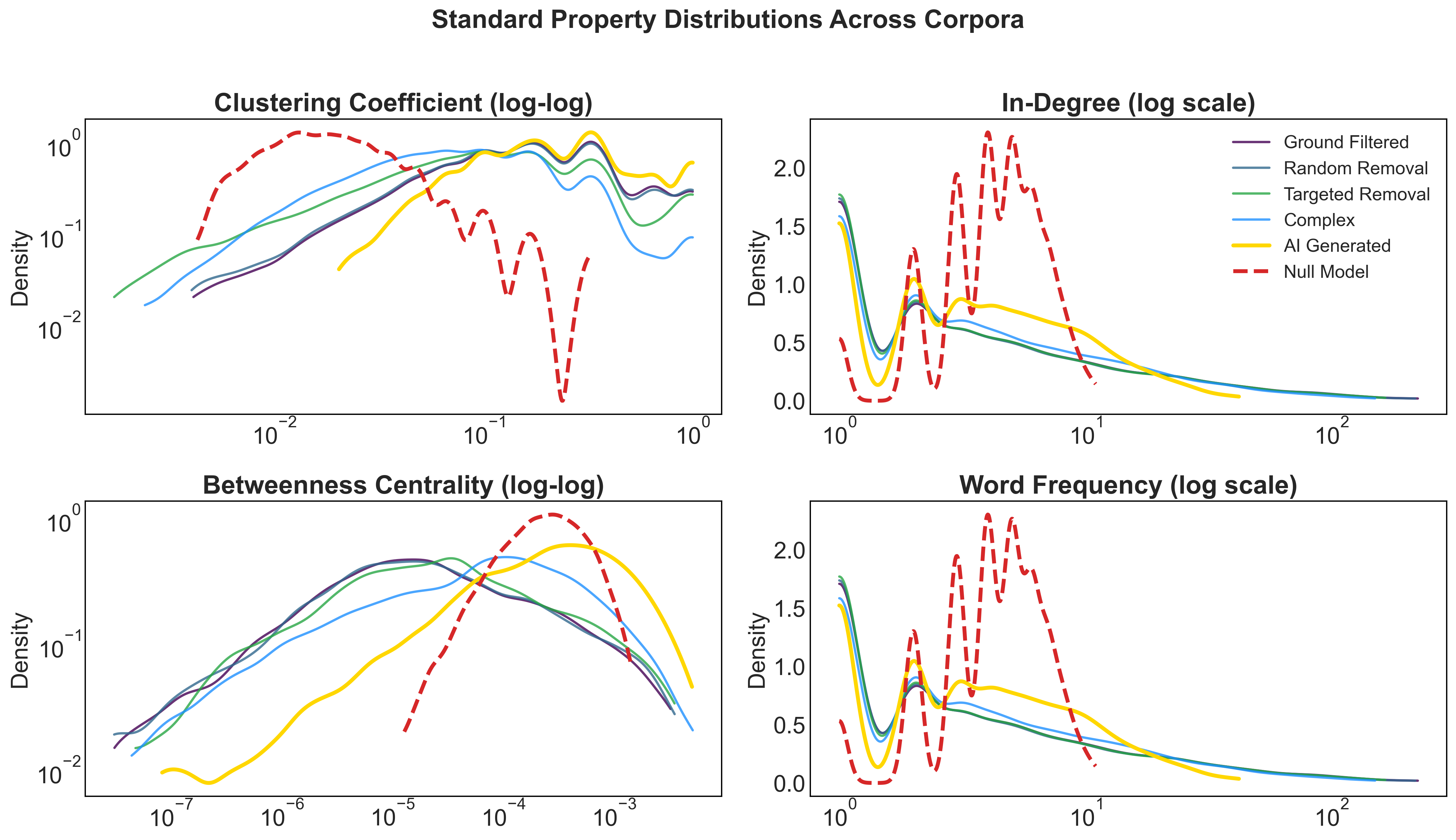}
    \caption{Distributions of four representative standard network properties across corpora. \textit{Clustering coefficient} and \textit{betweenness centrality} are shown on log-log scales to reveal the full extent of their distributional tails; \textit{in-degree} and \textit{word frequency} are shown on log scales. The null model (dashed) is a clear outlier on all measures, while the AI-generated corpus closely tracks the human distributions.}
    \label{fig:standard_panel}
\end{figure*}

The answer to the first question is clear and expected: standard network properties trivially distinguish the null model from intentional language. The degree-preserving randomization destroys higher-order structure (clustering, centrality hierarchies, hub distributions), producing distributions that are visibly and quantitatively different from those of any intentional corpus. This is illustrated in the panel of representative standard property distributions (Fig.~\ref{fig:standard_panel}), which includes log-log scale views of the \textit{clustering coefficient} and \textit{betweenness centrality} to reveal the full extent of their distributional tails.

The more interesting finding concerns the AI-generated corpus. To quantify the relative position of the AI and null model with respect to human language, we compute the Kolmogorov--Smirnov distance between each model's property distribution and the human reference cluster (defined as the averaged distribution across the four human corpora: GF, RR, TR, Complex). Since \textit{in-degree} $\equiv$ \textit{frequency} and \textit{out-degree} $\equiv$ \textit{definition length} in a definitional network, we report only the 10 independent properties. The results, presented in Table~\ref{tab:ks_distances}, show that the AI-generated corpus is closer to the human cluster than the null model on 8 of 10 independent properties.

\begin{table}[h!]
    \centering
    \caption{Kolmogorov--Smirnov distances to the human reference cluster for each independent standard property. \textit{In-degree} and \textit{out-degree} are omitted as they are identical to \textit{frequency} and \textit{definition length}, respectively, in a definitional network. The AI corpus is closer to human on 8 of 10 properties.}
    \label{tab:ks_distances}
    \begin{tabular}{l c c c}
        \toprule
        \textbf{Property} & \textbf{AI} & \textbf{Null} & \textbf{Closer} \\
        \midrule
        \multicolumn{4}{l}{Lexical Properties} \\
        \quad \textit{Frequency} & 0.193 & 0.707 & \textbf{AI} \\
        \quad \textit{Avg.\ def.\ token freq.} & 0.651 & 0.940 & \textbf{AI} \\
        \quad \textit{Max.\ def.\ token freq.} & 0.628 & 0.935 & \textbf{AI} \\
        \quad \textit{Def.\ length} & 0.294 & 0.101 & Null \\
        \quad \textit{Avg.\ def.\ token length} & 0.346 & 0.223 & Null \\[1ex]
        \multicolumn{4}{l}{Network Properties} \\
        \quad \textit{Clustering coeff.} & 0.279 & 0.554 & \textbf{AI} \\
        \quad \textit{PageRank} & 0.566 & 0.813 & \textbf{AI} \\
        \quad \textit{Closeness centrality} & 0.307 & 0.951 & \textbf{AI} \\
        \quad \textit{Betweenness centrality} & 0.291 & 0.897 & \textbf{AI} \\
        \quad \textit{Avg.\ path length} & 0.852 & 0.868 & \textbf{AI} \\
        \bottomrule
    \end{tabular}
\end{table}

Notably, the two properties where the null model is closer---\textit{definition length} and \textit{avg.\ def.\ token length}---reflect residual differences in the AI corpus's definition-length distribution after pruning, despite our distribution-controlled generation strategy (see Section~\ref{subsec:corpus_design} and Table~\ref{tab:def_length_dist}). The null model, by contrast, preserves the degree sequence of the Ground Filtered corpus by construction, so its definition-length distribution is identical to human by design. These two discrepancies are therefore attributable to the generation process rather than to structural deficiencies of the AI-generated lexicon.

This result establishes an important baseline: at the level of standard properties, the AI-generated corpus already resembles human language more closely than the null model does on all structurally meaningful measures. We now turn to SOD and TL to examine what additional structural information these recursive semantic measures provide.

\subsection{The Deep Structural Signature: TL Distributions}
\label{subsec:distributional_signature}

The preceding sections established two facts: (i) SOD and TL are independent from standard network properties, and (ii) standard properties, while distinguishing the null model, show the AI corpus to be broadly human-like. We now apply SOD and TL to examine what additional structural information they provide through the full distributional shape of the pairwise values. The analysis proceeds in three stages: first, we show that TL separates the null model from intentional language; second, that it detects the AI corpus as structurally distinct from human; and third, that the AI corpus is maximally distant from the null model, placing it at the opposite extreme of a structural depth continuum.

\subsubsection{TL Separates Null from Intentional Language}

\begin{figure}[h!]
    \centering
    \includegraphics[width=\columnwidth]{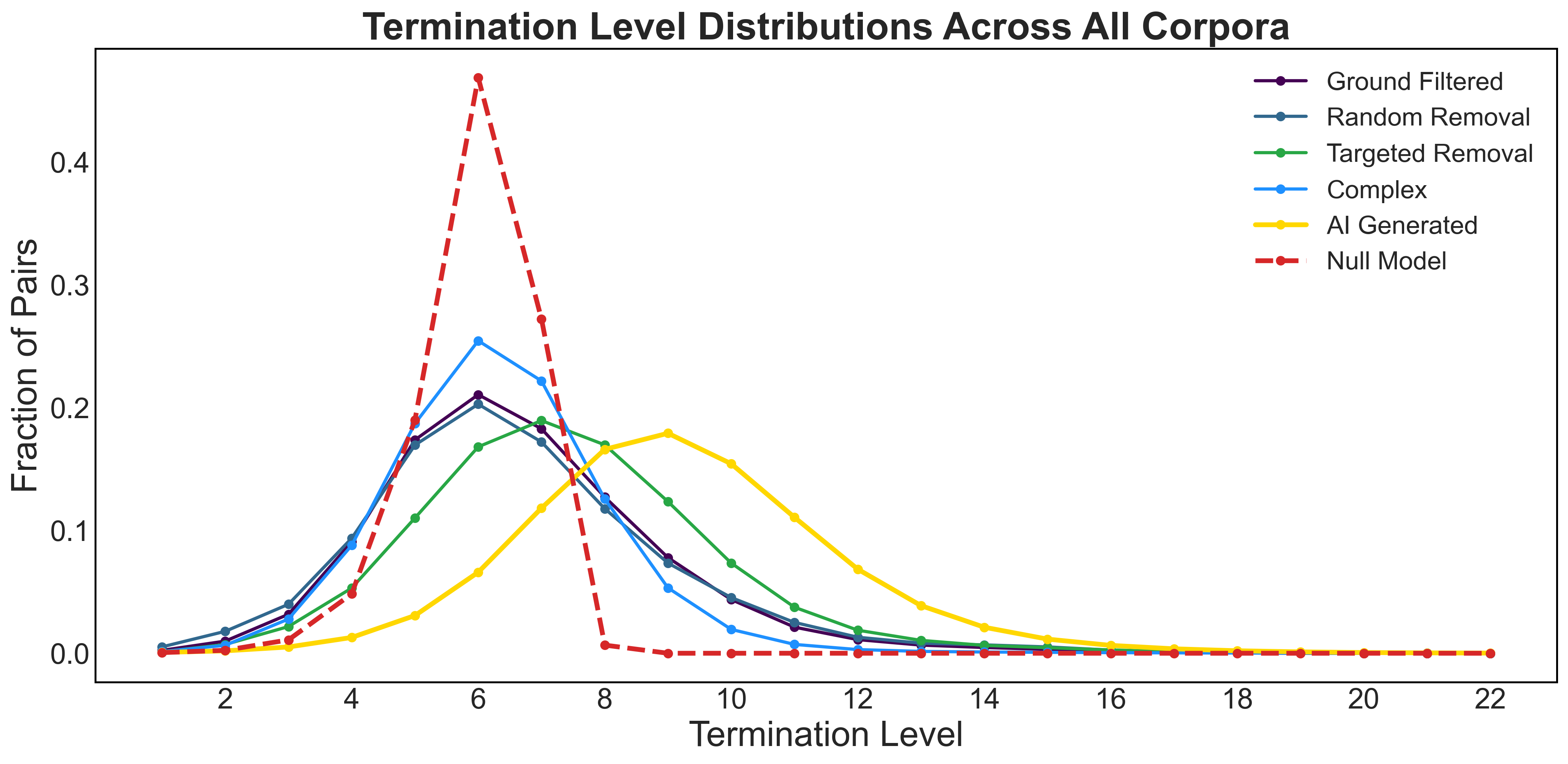}
    \caption{Termination Level distribution overlay (linear scale). All intentional corpora exhibit right-skewed distributions (human corpora to Termination Level$\,=22$--23, AI to$\,29$), while the null model is more symmetric and truncated at smaller values (max$\,=9$).}
    \label{fig:tl_overlay}
\end{figure}

The TL distributions across all $\sim N^2/2$ word pairs per corpus reveal a stark qualitative difference between intentional language and the null model. As shown in the distribution overlay (Fig.~\ref{fig:tl_overlay}), all intentional corpora---human and AI---exhibit right-skewed distributions, while the null model produces a symmetric, sharply truncated distribution with a maximum TL of only 9.

Since TL is a discrete, non-negative integer quantity, we fit three discrete distributions---Poisson, binomial, and negative binomial---and select among them using the Bayesian Information Criterion (BIC). The negative binomial degenerates to Poisson for all corpora, confirming equidispersion ($\text{variance} \approx \text{mean}$). BIC decisively selects the binomial as the best fit for all corpora (Table~\ref{tab:distribution_fits}), with the sole exception of Random Removal, where the near-equidispersion ($\text{var}/\text{mean} = 0.86$) leads to a marginal Poisson preference.

The binomial parameters reveal two structural features. First, the success probability $p$ cleanly separates the null model from intentional language: the null model has $p = 0.66$, while all intentional corpora cluster tightly around $p \approx 0.30$ (range 0.29--0.32). On this parameter, the AI corpus ($p = 0.32$) is indistinguishable from human corpora---confirming, at the distributional level, the same finding that standard properties show in Table~\ref{tab:ks_distances}. Second, the number-of-trials parameter $n$ encodes the structural depth ordering: Null ($n = 9$) $<$ Human ($n = 22$--$23$) $<$ AI ($n = 29$). The null model's recursion is shallow but ``easy'' (high $p$, low $n$), terminating quickly due to the absence of deep structure. Intentional corpora have ``harder'' recursion (low $p$) but much greater depth (high $n$), reflecting genuine semantic organization that requires more recursive levels to converge.

\begin{table}[h!]
    \centering
    \caption{Binomial distribution parameters fitted to pairwise Termination Level values, with Bayesian Information Criterion (BIC) model selection. $\Delta\text{BIC} = \text{BIC}_{\text{Poisson}} - \text{BIC}_{\text{Binomial}}$: positive values indicate binomial preference, negative values Poisson preference. The negative binomial degenerates to Poisson for all corpora. The $p$ parameter separates null ($p=0.66$) from intentional corpora ($p \approx 0.30$); $n$ encodes the depth ordering.}
    \label{tab:distribution_fits}
    \begin{tabular}{l c c r}
        \toprule
        \textbf{Corpus} & \textbf{Binom.\ }$n$ & \textbf{Binom.\ }$p$ & $\Delta$\textbf{BIC} ($\times 10^6$) \\
        \midrule
        Ground Filtered & 22 & 0.30 & $+6.1$ \\
        Random Removal & 22 & 0.30 & $-4.6$ \\
        Targeted Removal & 23 & 0.32 & $+5.9$ \\
        Complex & 22 & 0.29 & $+20.4$ \\
        AI Generated & 29 & 0.32 & $+8.0$ \\
        Null Model & 9 & 0.66 & $+133.2$ \\
        \bottomrule
    \end{tabular}
\end{table}

\subsubsection{TL Detects AI as Structurally Distinct}

While all intentional corpora share similar binomial parameters ($p \approx 0.30$, $n = 22$--$29$), the AI corpus is clearly distinguishable from human corpora. The summary statistics (Table~\ref{tab:tl_summary}) reveal that the AI has a notably higher mean TL (9.19 vs.\ 6.32--7.39 for human), a shifted mode (9 vs.\ 6--7), and deeper maximum recursion (29 vs.\ 22--23).

\begin{table}[h!]
    \centering
    \caption{Summary statistics of pairwise Termination Level distributions.}
    \label{tab:tl_summary}
    \begin{tabular}{l c c c}
        \toprule
        \textbf{Corpus} & \textbf{Mean} & \textbf{Mode} & \textbf{Max} \\
        \midrule
        Ground Filtered & 6.66 & 6 & 22 \\
        Random Removal & 6.64 & 6 & 22 \\
        Targeted Removal & 7.39 & 7 & 23 \\
        Complex & 6.32 & 6 & 22 \\
        AI Generated & 9.19 & 9 & 29 \\
        Null Model & 5.95 & 6 & 9 \\
        \bottomrule
    \end{tabular}
\end{table}

The tail structure (Table~\ref{tab:tail_structure}) quantifies this difference sharply: 59.8\% of AI pairs exceed TL$\,=8$ (vs.\ 8.7\%--27.9\% for human), and 26.5\% exceed TL$\,=10$ (vs.\ 1.5\%--8.2\%). The AI-generated lexicon produces deeper recursive expansion than human language, a distinction that SOD and TL detect but that is not apparent from standard network properties alone.

\begin{table}[h!]
    \centering
    \caption{Extended range of Termination Level distributions: percentage of word pairs exceeding Termination Level thresholds, quantifying the depth of recursive semantic structure.}
    \label{tab:tail_structure}
    \begin{tabular}{l c c}
        \toprule
        \textbf{Corpus} & \textbf{\% above TL=8} & \textbf{\% above TL=10} \\
        \midrule
        Ground Filtered & 17.1 & 4.9 \\
        Random Removal & 18.1 & 6.2 \\
        Targeted Removal & 27.9 & 8.2 \\
        Complex & 8.7 & 1.5 \\
        AI Generated & 59.8 & 26.5 \\
        Null Model & 0.0001 & 0.0 \\
        \bottomrule
    \end{tabular}
\end{table}

\begin{figure*}[t!]
    \centering
    \includegraphics[width=\textwidth]{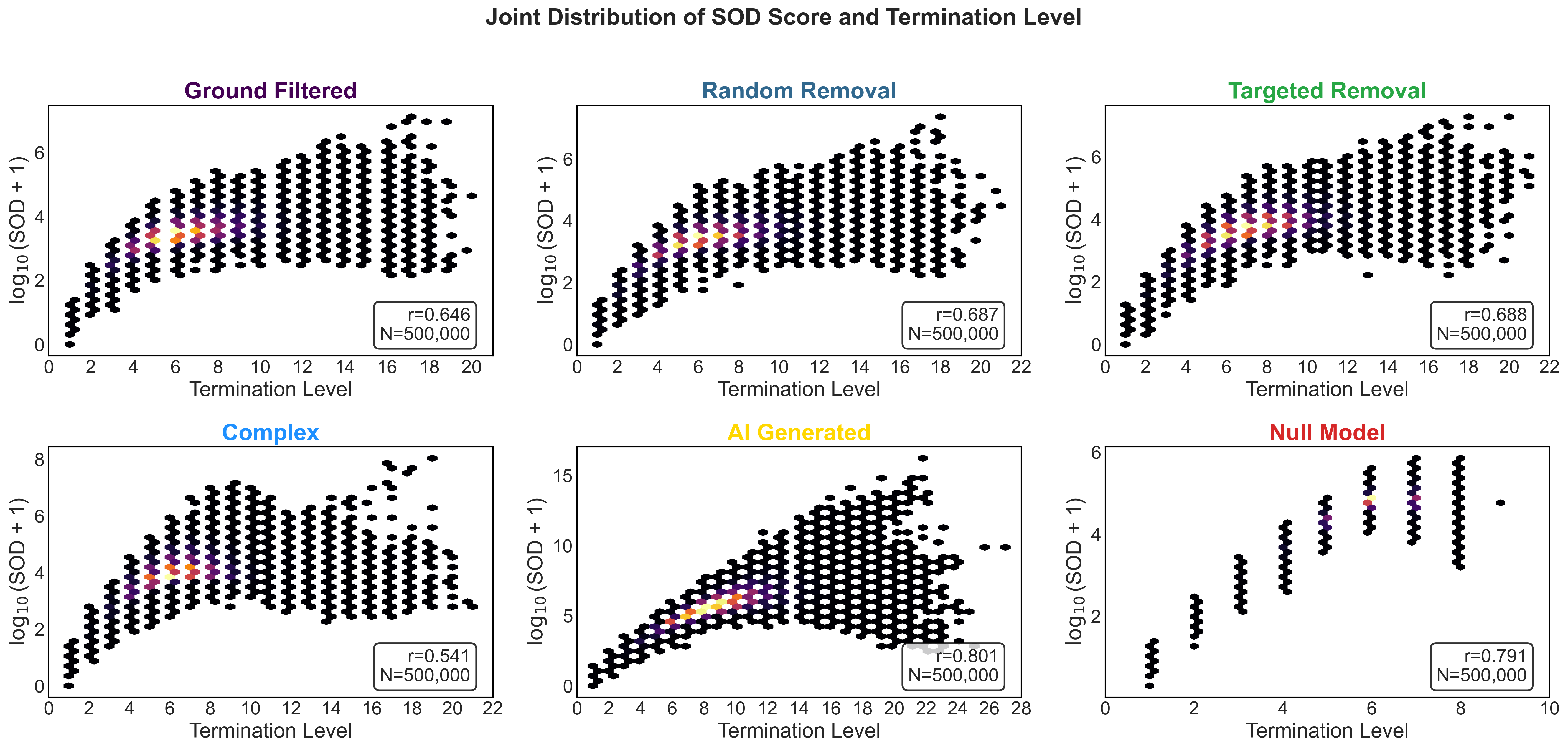}
    \caption{Hexbin density plots of Strong Ontological Differentiation vs.\ Termination Level for all corpora, with each subplot extending to the corpus's observed maximum Termination Level. Human and AI corpora occupy an extended region with correlated structure; the AI extends further along both axes. The null model is confined to a compact cluster at low values.}
    \label{fig:hexbin}
\end{figure*}

The joint SOD--TL structure is visualized in the hexbin panel (Fig.~\ref{fig:hexbin}). All intentional corpora occupy an extended region of the SOD--TL plane with a characteristic positive correlation, while the null model is confined to a compact cluster at low SOD and low TL values. The AI corpus occupies the same structural plane as human corpora but extends further along both axes, consistent with its deeper recursive architecture.

\subsubsection{AI Is Maximally Distant from Null: The Structural Depth Ordering}

The most revealing finding emerges from the pairwise distance analysis. We compute four distributional distance metrics on TL: Kolmogorov--Smirnov (KS) statistic \cite{Massey1951KS}, Earth Mover's Distance (EMD) \cite{Rubner2000EMD}, Jensen--Shannon (JS) divergence \cite{Lin1991JS}, and mean tail structure distance. On every TL-based metric, the corpus most distant from the AI is the null model (Table~\ref{tab:anti_null}).

\begin{table}[h!]
    \centering
    \caption{For each Termination Level-based distance metric, the distance from AI to Null is the largest in the AI row of the pairwise distance matrix. The AI corpus is maximally distant from the structureless null model on every semantic-depth measure. KS: Kolmogorov--Smirnov; EMD: Earth Mover's Distance; JS: Jensen--Shannon.}
    \label{tab:anti_null}
    \begin{tabular}{l c c}
        \toprule
        \textbf{Metric} & \textbf{AI--Null} & \textbf{Next largest} \\
        \midrule
        KS (TL) & 0.758 & 0.551 (Complex) \\
        EMD (TL) & 3.236 & 2.866 (Complex) \\
        JS (TL) & 0.626 & 0.455 (Complex) \\
        Tail Structure & 0.316 & 0.281 (Complex) \\
        \bottomrule
    \end{tabular}
\end{table}

The JS divergence analysis crystallizes this finding. The internal JS divergence among the four human corpora is 0.1252, establishing the natural scale of variation within human language. The AI and null model sit at comparable JS distances from the human cluster (AI: 0.3699; Null: 0.3657), but on opposite sides of a structural depth continuum. The AI--Null JS divergence of 0.6263 is the largest value in the entire pairwise matrix, confirming that the AI corpus is the maximally ``anti-null'' corpus: it possesses the deepest recursive semantic structure of any corpus tested.

This result constitutes our central finding. SOD and TL reveal a structural depth ordering---Null $<$ Human $<$ AI---that standard network properties alone do not show. The binomial fit captures this ordering in its parameters: the null model is shallow and tightly bounded ($n = 9$, $p = 0.66$); human corpora exhibit moderate depth ($n = 22$--$23$, $p \approx 0.30$); and the AI corpus reaches the deepest recursion ($n = 29$, $p = 0.32$). The $p$ parameter confirms that AI shares the same type of recursive structure as human language ($p \approx 0.30$ for both, vs.\ $p = 0.66$ for null), while $n$ reveals the depth at which they differ. Rather than a binary distinction between ``human'' and ``non-human,'' OD reveals a continuum of structural depth along which different types of lexicons can be positioned and compared.


\section{Discussion and Conclusions}
\label{sec:conclusions}

We applied the Ontological Differentiation framework to the structural analysis of linguistic corpora, demonstrating that SOD and TL---which formalize semantic distance through recursive definitional analysis---provide analytical capabilities that complement standard network and lexical properties. Our investigation proceeded in three stages, leading to a set of clear conclusions.

First, by correlating the log-averaged SOD score and the average TL with a comprehensive suite of lexical and network properties, we showed that these OD-derived indicators are independent from standard network properties. While they show moderate correlations with properties related to definitional content (\textit{token frequency}, \textit{token length}), they are largely decoupled from canonical centrality measures such as \textit{in-degree}, \textit{PageRank}, and \textit{betweenness centrality}. The strong mutual correlation between SOD and TL ($r=0.81$) confirms they capture complementary aspects of the same underlying quantity---recursive definitional depth---which is distinct from network topology.

Second, we demonstrated that standard network properties, while effective at trivially distinguishing the null model from intentional language, reveal the AI-generated corpus to be broadly human-like. On 8 of 10 independent standard properties, the AI corpus is closer to the human reference cluster than the null model is, as measured by Kolmogorov--Smirnov distance. This finding is consistent with recent results showing that LLM-generated networks closely reproduce human structural topology on standard properties \cite{Fang2025LLMNetworks, Ferrara2025StructurallyHuman}.

Third, and most significantly, we revealed a structural depth ordering that standard network properties alone do not show: Null $<$ Human $<$ AI. BIC-based model selection identifies the binomial distribution as the best fit for all corpora, with its two parameters encoding this ordering. The success probability $p$ separates the null model ($p = 0.66$) from intentional corpora ($p \approx 0.30$, AI included), while the depth parameter $n$ orders corpora from shallow (Null, $n = 9$) through moderate (Human, $n = 22$--23) to deep (AI, $n = 29$). On every TL-based distance metric---KS statistic, Earth Mover's Distance, Jensen--Shannon divergence, and tail structure distance---the AI corpus is maximally distant from the null model. While the AI and null model sit at comparable JS distances from the human cluster (AI: 0.37; Null: 0.37), the AI--Null JS divergence of 0.63 is the largest in the entire pairwise matrix, confirming that these two corpora occupy opposite extremes of the structural depth spectrum with human language in between.

The primary contribution of this paper is therefore the demonstration that SOD and TL---which formalize semantic distance through recursive definitional analysis---serve as an effective semantics-based analytical tool for the structural characterization of linguistic corpora. Standard lexical and network properties capture the topological and surface-textual organization of a lexicon, and as we have shown, they are effective at distinguishing intentional language from random connectivity. SOD and TL complement these measures by probing recursive semantic depth. In Ref.~\cite{GarciaCuadrillero2026PRE}, we demonstrated that SOD scores align with intuitive semantic similarity. Here, we have shown that the distributional shapes of both SOD and TL provide structural fingerprints that can separate, detect, and position corpora along a continuum of semantic depth---capabilities we demonstrated through the comparative analysis of human, AI, and null model lexicons.

Where standard properties answer the question ``does this corpus have the right topological shape?'', SOD and TL answer a complementary question: ``does this corpus possess recursive definitional depth that reflects the compositional nature of meaning?'' The AI corpus passes both tests: it matches human corpora on 8 of 10 standard properties, and it shares the same binomial $p$ parameter as human language ($p \approx 0.30$ vs.\ $p = 0.66$ for the null model)---confirming that GPT-5.4 has generated a lexicon with genuine semantic structure, not merely surface-level statistical plausibility. But SOD and TL go further: they detect the AI as structurally distinct from human (deeper $n$, extended tail), identify it as belonging to the intentional group (joint SOD--TL structure), and position it as maximally anti-null on the structural depth continuum. This analytical capacity---separating, detecting, and positioning---makes OD a practical semantics-based tool for characterizing any lexicon's semantic architecture.

The power of this OD-based framework lies in its fundamental generality. Our application to English and a single generative model serves as a proof-of-concept, but the methodology is language- and model-agnostic. More profoundly, the framework is applicable to any complex, compositional system where entities are defined in terms of other entities from the same set. We have recently applied a variant of OD---also based on the uncancelled-element formulation introduced here---to dynamical systems, where it has proven effective at identifying phase-space structures \cite{GarciaCuadrillero2026STOD}. This opens novel opportunities for structural validation in domains far beyond linguistics, offering a tool for probing the architectural integrity of complex systems across diverse scientific domains.

\section*{Acknowledgments}
The authors acknowledge financial support from grants PRIORITY (PID2021-127202NB-C22, to JAC) and PID2024-157869NB-I00, both funded by MCIN / AEI / 10.13039 / 501100011033 and ``ERDF A way of making Europe''. 

The authors acknowledge computing resources at the Magerit Supercomputer of the Universidad Polit\'{e}cnica de Madrid.

\section*{Declaration of generative AI and AI-assisted technologies in the writing process}
Generative AI tools were used to improve the clarity and readability of the manuscript.
All content generated using these tools was critically reviewed, verified, and edited by the authors,
who accept full responsibility for the final version of the article.

\bibliography{myreferences}

\end{document}